\documentclass[letterpaper]{article} % DO NOT CHANGE THIS
\usepackage{aaai2027}  % DO NOT CHANGE THIS
\usepackage[hyphens]{url}  % DO NOT CHANGE THIS
\usepackage{graphicx} % DO NOT CHANGE THIS
\usepackage{natbib}  % DO NOT CHANGE THIS AND DO NOT ADD ANY OPTIONS TO IT
\usepackage{caption} % DO NOT CHANGE THIS AND DO NOT ADD ANY OPTIONS TO IT
\usepackage{algorithm}
\usepackage{algorithmic}

\usepackage{booktabs}
\usepackage{amsmath,amssymb,amsfonts}
\usepackage{amsthm}

\usepackage{newfloat}
\usepackage{listings}
\DeclareCaptionStyle{ruled}{labelfont=normalfont,labelsep=colon,strut=off} % DO NOT CHANGE THIS
\floatstyle{ruled}
\newfloat{listing}{tb}{lst}{}
\floatname{listing}{Listing}

\usepackage{booktabs}

\newtheorem{definition}{Definition}
\newtheorem{proposition}{Proposition}
\newtheorem{theorem}{Theorem}
\newtheorem{lemma}{Lemma}

\newcommand{\domain}{\mathcal{D}}
\newcommand{\task}{\mathcal{T}}

\newcommand{\repairs}{\Delta}

\title{Is Action Repair Enough for Embodied Planning? \\ Joint Grounding-Action Repair from Plan Evidence}
\author {
    Zhiyang Liu\textsuperscript{\rm 1}\equalcontrib,
    Run Xu\textsuperscript{\rm 1}\equalcontrib,
    Rui Zheng\textsuperscript{\rm 2}\equalcontrib, 
    Jiawei Sun\textsuperscript{\rm 3},
    Chenchen Liu\textsuperscript{\rm 3},
    Wanze Li\textsuperscript{\rm 3},
    Yuwei Wu\textsuperscript{\rm 3}, \\
    Jiahui Li\textsuperscript{\rm 3},
    Sheng Guo\textsuperscript{\rm 3},
    Marcelo H Ang Jr\textsuperscript{\rm 3},
    Hongliang Guo\textsuperscript{\rm 1}\corresponding
}
\affiliations {
    \textsuperscript{\rm 1}College of Computer Science, Sichuan University\\
    \textsuperscript{\rm 2}Singapore University of Technology and Design\\
    \textsuperscript{\rm 3}National University of Singapore\\
    iszhiyang@gmail.com, guohongliang@scu.edu.cn
}

\begin{document}

\maketitle

\begin{abstract}

Embodied planning is a key capability in agentic
robotics, enabling agents to transform perceptual
observations and task instructions into executable
action sequences through symbolic grounding and
reasoning. Recent action-repair methods improve such systems by revising flawed action domains from plan evidence. However, they typically assume that task-specific symbolic grounding is error-free, an assumption that is difficult to satisfy in robotic applications with noisy perception and language. When grounding errors are excluded from the repair space, action repair may fail to resolve the inconsistency or may incorrectly modify reusable action rules to compensate for task-local mistakes. We study embodied planning systems in which action and grounding flaws may coexist and introduce Joint Grounding-Action Repair. Given positive plans and negative plans annotated with their expected failure points, our conflict-guided method searches for a minimum-cost combination of action-schema and grounded-problem edits consistent with all evidence. Experiments with mixed flaws motivated by realistic embodied-planning pipelines demonstrate the complementarity of the two repair spaces and the need to repair both components jointly. 
\end{abstract}

\begin{links}
    \link{Code}{https://github.com/iszhiyang/JointRepair}
    % \link{Datasets}{https://aaai.org/example/datasets}
    % \link{Extended version}{https://aaai.org/example/extended-version}
\end{links}

\section{Introduction}

A central challenge in agentic robotics is enabling
autonomous agents to improve their planning capabilities
through execution feedback. Neuro-symbolic embodied
planning typically grounds perceptual observations and
task instructions into a symbolic planning problem and
invokes a planner over reusable action knowledge
\cite{lin2023grounded,rana2023sayplan,liu2023llmp,wang2025ialp}.
This pipeline follows the domain--problem decomposition
of the Planning Domain Definition Language (PDDL)
\cite{mcdermott1998pddl}, where the domain defines
predicates and action schemas, while each problem
specifies a grounded initial state and goal.
Recent systems derive task-specific representations
from language, sensor observations, 3D scene graphs,
and visual-topological maps
\cite{lin2023grounded,rana2023sayplan,wang2025ialp,
lymperopoulos2025act,ye2026uniplan}, while others
synthesize action knowledge from demonstrations and
robot experience \cite{shah2025real,huang2026pddllm,
unidomain2025}. Regardless of their origins,
task-specific grounding and reusable action knowledge
jointly determine plan validity and executability.

\begin{figure*}[t]
    \centering
    \includegraphics[width=\textwidth]{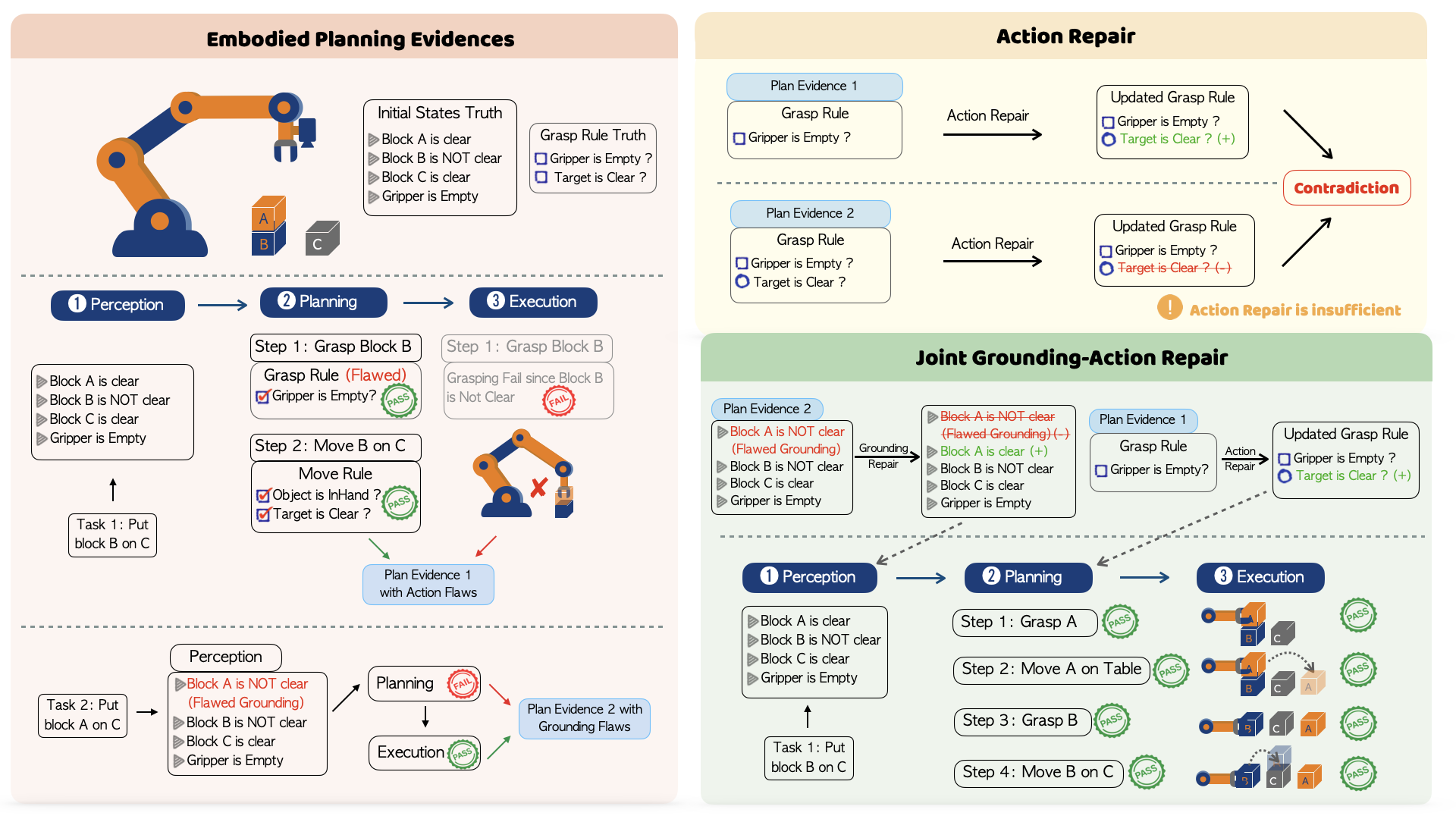}
    \caption{Overview of the proposed repair setting.
    Failures in embodied planning may originate from
    reusable action knowledge, task-specific symbolic
    grounding, or both. A grounding error can cause
    action-only repair to introduce contradictory
    changes to a shared action rule. Given positive
    and negative plan evidence, Joint Grounding--Action
    Repair considers both sources of inconsistency and
    searches for a minimum-cost combination of
    action-schema and grounded-problem edits.}
    \label{fig:overview}
\end{figure*}

One approach to improving planning through execution
feedback is to repair flawed action schemas, which may
arise from manual specification, limited experience,
or transfer across environments. A growing body of work
on action repair revises existing planning domains by
adding or removing action preconditions and effects
\cite{gragera2023planning,lin2023automated,bercher2025survey}.
Such methods exploit different forms of evidence,
including valid plans, action observations, and
counterexample plans
\cite{lin2023automated,gragera2025gains,lin2025told}.
Despite these differences, existing methods typically
assume error-free initial states and goals, attributing
all inconsistencies to reusable action knowledge.

Yet task-specific grounding cannot be assumed to be
error-free in embodied systems. Unlike classical planning
settings, embodied systems must infer initial-state and
goal facts from partial perceptual observations and
natural-language instructions. We refer to errors in
these inferred facts as grounding flaws.
Prior work reports perception errors, goal
misunderstandings, spatial ambiguity, and violations
of grounded predicates in generated plans
\cite{lin2023grounded,ren2023robots,chia2024cando,
rana2023sayplan}. More broadly, mapping continuous
observations to discrete symbolic predicates remains
a challenging symbol-grounding problem
\cite{lymperopoulos2025act,han2024interpret}.
Thus, realistic embodied systems may contain
action and grounding flaws simultaneously, leaving
the source of an observed inconsistency unclear during repairing.
This raises a natural question: \textbf{Is action repair enough for embodied planning when action and grounding flaws coexist?}

To answer this question, we consider embodied planning
systems in which both types of flaws may coexist.
As illustrated on the left of Figure~\ref{fig:overview},
planning and execution provide positive plans and
negative plans annotated with their expected failure
points. However, an observed inconsistency does not
directly reveal whether the underlying flaws lie in
the action domain, the grounding, or both.

Under this setting, our answer is negative: action repair alone can be
insufficient when action and grounding flaws coexist.
We establish this claim theoretically and empirically.
Figure~\ref{fig:overview} illustrates this limitation
through a blocks-world example. In Plan Evidence~1,
the grounded problem is correct, but the grasp schema
is missing the precondition that the target must be
clear. The planner therefore accepts a plan beginning
with grasping \(B\), although execution fails because
\(A\) is on top of \(B\). Explaining this evidence
requires adding the missing clear-target precondition.
After adding this precondition, the repaired grasp
schema becomes inconsistent with Plan Evidence~2
because the problem incorrectly grounds \(A\) as
not clear, causing the planner to reject a grasp that
succeeds during execution. If the grounding is assumed
to be error-free, action repair instead removes the
same precondition. The two pieces of evidence thus
demand incompatible edits to the shared grasp schema:
one requires the precondition to be added, whereas
the other requires it to be removed. Action-only
repair therefore cannot reconcile both sources of error
without modifying the wrong component.

Motivated by this limitation in practical embodied planning systems, we introduce
\emph{Joint Grounding--Action Repair}, which treats
both reusable action schemas and task-specific grounded
problems as repairable. Given positive plans and
negative plans annotated with their expected failure
points, our conflict-guided method searches for a
minimum-cost combination of (lifted) action-schema
and grounded-problem edits consistent with all evidence.
As illustrated in the bottom-right of
Figure~\ref{fig:overview}, joint repair adds the
missing precondition from Plan Evidence~1 while
correcting the flawed grounding in Plan Evidence~2,
thereby explaining both pieces of evidence without
contradiction. Experiments under action, grounding,
and mixed flaws demonstrate the complementary roles
of the two repair spaces, with joint repair consistently
achieving higher repair completion under mixed
corruptions.

Our contributions are threefold:
\begin{itemize}
    \item We formulate the repair of embodied planning systems in which
    action and grounding flaws may coexist, and show theoretically and experimentally that restricting repair to action schemas can be insufficient.

    \item We propose \emph{Joint Grounding--Action Repair}, a conflict-guided
    method that finds a minimum-cost combination of action-schema and
    grounded-problem edits consistent with positive and negative plan evidence.

    \item We conduct experiments under action, grounding, and mixed flaws,
    demonstrating the complementarity of the two repair spaces and the need
    to consider them jointly.
\end{itemize}

\section{Problem Formulation}
\label{sec:problem}

This section formalizes joint grounding--action repair in three
steps. We first define the shared-domain planning setting and
the plan evidence used to evaluate a system. We then define the
allowed action and grounding repairs and how they modify the
system. Finally, we formulate repair as a minimum-cost
evidence-consistency problem.

\paragraph{Planning Setting and Plan Evidence.}
\label{sec:planning-evidence}

We follow the lifted STRIPS setting of prior work,
\citet{lin2025told}, and extend it to task-specific grounding
repairs and goal-level plan failures.

Let $Q$ be a finite set of task indices. All tasks share a
planning domain $\domain=(\mathcal{P},\mathcal{A})$, where
$\mathcal{P}$ is a set of predicates and $\mathcal{A}$ is a set
of parameterized action schemas. Each action schema
$\alpha\in\mathcal{A}$ contains positive and negative
preconditions,
$\mathrm{pre}^{+}(\alpha)$ and
$\mathrm{pre}^{-}(\alpha)$, and add and delete effects,
$\mathrm{eff}^{+}(\alpha)$ and
$\mathrm{eff}^{-}(\alpha)$. 
% Each task $q\in Q$ is represented
For each task index $q\in Q$, we use \emph{task $q$} to refer to the task represented by
$\task_q=(O_q,I_q,g_q)$, where $O_q$ is its object set,
$I_q$ is its initial state, and $g_q$ is its goal. Both
$I_q$ and $g_q$ contain well-formed ground atoms over
$O_q$. The pair
$(\domain,\task_q)$ defines the planning problem for task $q$.
Thus, the domain contains action knowledge shared across tasks,
whereas each task provides its own objects, initial facts, and
goal.
Instantiating an action schema $\alpha$ with objects from $O_q$
produces a ground action $a$. It is applicable in state $s$ if
$\mathrm{pre}^{+}(a)\subseteq s$ and
$\mathrm{pre}^{-}(a)\cap s=\emptyset$. Its successor state is
$\gamma(s,a)=\bigl(s\setminus\mathrm{eff}^{-}(a)\bigr)
\cup\mathrm{eff}^{+}(a)$. Consider a plan
$\pi=\langle a_1,\ldots,a_n\rangle$. Starting from
$s_0=I_q$, the plan is executable if every $a_i$ is
applicable in the state reached after its preceding prefix. It
solves $(\domain,\task_q)$ if it is executable and its final
state satisfies $g_q\subseteq s_n$.

% We use positive and annotated negative plans as fixed evidence
% about the intended planning problem. A positive plan should
% solve the repaired problem. A negative plan specifies either
% the first action that should be inapplicable or a goal failure
% after all actions have been executed.

% \begin{definition}[Plan failure index]
% \label{def:failure-index}
% For a plan $\pi=\langle a_1,\ldots,a_n\rangle$, define
% $\operatorname{fail}_{\domain,\task_q}(\pi)$ as $i$ if $a_i$
% is the first inapplicable action, as $n+1$ if $\pi$ is
% executable but $g_q\nsubseteq s_n$, and as $\bot$ if $\pi$
% solves $(\domain,\task_q)$.
% \end{definition}

% For each task $q$, let $\Pi_q^{+}$ be its positive plans and let
% $\Pi_q^{-}$ contain annotated negative plans $(\pi,\kappa)$
% with $\kappa\in\{1,\ldots,|\pi|+1\}$. For
% $(\pi,\kappa)\in\Pi_q^{-}$, an annotation
% $\kappa\leq|\pi|$ requires the $\kappa$th action to be the first
% inapplicable action, while $\kappa=|\pi|+1$ requires the plan to
% be executable but not goal-achieving.

We use positive and annotated negative plans as fixed evidence
about the intended planning problem. For a plan
$\pi=\langle a_1,\ldots,a_n\rangle$, let
$\operatorname{fail}_{\domain,\task_q}(\pi)$ be the index of its
first inapplicable action. If $\pi$ is executable, the index is
$n+1$ when its final state $s_n$ fails to satisfy the goal
($g_q\nsubseteq s_n$), and $\bot$ when $\pi$ solves
$(\domain,\task_q)$.
For each task $q$, let $\Pi_q^{+}$ be the set of positive plans,
which must solve the repaired problem, and let $\Pi_q^{-}$ be
the set of annotated negative plans $(\pi,\kappa)$, where
$\kappa\in\{1,\ldots,|\pi|+1\}$ is the required failure index
of $\pi$.

\begin{definition}[Evidence consistency]
\label{def:evidence-consistency}
A planning problem $(\domain,\task_q)$ is
\emph{evidence-consistent} with
$(\Pi_q^{+},\Pi_q^{-})$ if
$\operatorname{fail}_{\domain,\task_q}(\pi)=\bot$ for every
$\pi\in\Pi_q^{+}$ and
$\operatorname{fail}_{\domain,\task_q}(\pi)=\kappa$ for every
$(\pi,\kappa)\in\Pi_q^{-}$, where $\kappa\in\{1,\ldots,|\pi|+1\}$.
\end{definition}

The original, potentially flawed system and its fixed evidence
are $\mathcal{I}^{0}=(\domain^{0},
\{\task_q^{0}\}_{q\in Q})$ and
$\mathcal{E}=\{(\Pi_q^{+},\Pi_q^{-})\}_{q\in Q}$. Repairs may
modify the domain, initial states, and goals, but not the plans
or their annotations.

% When aggregate evidence sets are needed, we retain the task
% index: $\planspos=\{(q,\pi)\mid q\in Q,
% \pi\in\Pi_q^{+}\}$ and $\plansneg=\{(q,\pi,\kappa)\mid q\in Q,
% (\pi,\kappa)\in\Pi_q^{-}\}$. The task index is necessary
% because the same action sequence may behave differently under
% different initial states and goals.

\paragraph{Repair Space.}
\label{sec:repair-space}

We consider two repair levels. An \emph{action repair} changes
a parameterized action schema in the shared domain and may
therefore affect every task. A \emph{grounding repair} changes
an initial-state or goal fact in one specific task and does not
affect any other task.
Grounding repairs only modify task-specific symbolic facts.
They do not change the object set, predicate vocabulary,
predicate signatures, or action parameters.

Let $\mathcal{C}_D=\{\mathrm{pre}^{+},
\mathrm{pre}^{-},\mathrm{eff}^{+},\mathrm{eff}^{-}\}$ be the
action components that may be repaired, and let
$\mathcal{C}_G=\{\mathsf{init},\mathsf{goal}\}$ be the task
components. The corresponding repair locations are
$\mathcal{L}_D=\mathcal{A}\times\mathcal{C}_D$ and
$\mathcal{L}_G=Q\times\mathcal{C}_G$, with joint location set
$\mathcal{L}_J=\mathcal{L}_D\cup\mathcal{L}_G$.
% An action location $(\alpha,\chi)\in\mathcal{L}_D$ identifies
% component $\chi$ of action schema $\alpha$. Following the
% compatibility condition of prior work \cite{lin2025told}, an
% atom is admissible at this location only if it can be formed
% from the parameters of $\alpha$. A grounding location
% $(q,\sigma)\in\mathcal{L}_G$, where $\sigma\in\{\mathrm{init},\mathrm{goal}\}$, identifies the initial state or
% goal of task $q$, and an atom is admissible there if it is
% well formed over $O_q$.
An action location $(\alpha,\chi)\in\mathcal{L}_D$, $\chi\in\mathcal{C}_D$, identifies
component $\chi$ of action schema $\alpha$. Following the
compatibility condition of prior work \cite{lin2025told},
admissible atoms at this location use only the parameters of
$\alpha$. A grounding location $(q,\sigma)\in\mathcal{L}_G$,
$\sigma\in\mathcal{C}_G$, identifies the
initial state or goal of task $q$. Admissible atoms there are
ground atoms over $O_q$. In both cases, atoms must match their
predicate signatures, including argument types.
Let $\operatorname{Adm}(\ell)$ denote the set of admissible
atoms at location $\ell$.

\begin{definition}[Atomic repair]
\label{def:atomic-repair}
An \emph{atomic repair} is a tuple
$r=(\ell,p,op)$, where $\ell\in\mathcal{L}_J$ is a repair
location, $p\in\operatorname{Adm}(\ell)$, and
$op\in\{\mathsf{add},\mathsf{del}\}$. It is an action repair if
$\ell\in\mathcal{L}_D$ and a
grounding repair if $\ell\in\mathcal{L}_G$.
\end{definition}

% Let $\operatorname{Adm}(\ell)$ denote the atoms admissible at
% location $\ell$, and let $\operatorname{cont}^{0}(\ell)$ denote
% its content in the original system. 
Let $\operatorname{cont}^{0}(\ell)$ denote the content of location
$\ell$ in the original system.
In particular,
$\operatorname{cont}^{0}((\alpha,\chi))=\chi^{0}(\alpha)$,
$\operatorname{cont}^{0}((q,\mathsf{init}))=I_q^{0}$, and
$\operatorname{cont}^{0}((q,\mathsf{goal}))=g_q^{0}$.
For $X\in\{D,G\}$, the candidate universe $\repairs_X$
contains every addition $(\ell,p,\mathsf{add})$ for which
$\ell\in\mathcal{L}_X$ and
$p\in\operatorname{Adm}(\ell)\setminus
\operatorname{cont}^{0}(\ell)$, together with every deletion
$(\ell,p,\mathsf{del})$ for which $\ell\in\mathcal{L}_X$ and
$p\in\operatorname{cont}^{0}(\ell)$. Thus, candidate repairs
add admissible atoms that are absent or delete atoms that are
present. The joint repair universe is
$\repairs_J=\repairs_D\cup\repairs_G$.

For a repair set $\delta\subseteq\repairs_J$, define
$\operatorname{Add}_{\delta}(\ell)=
\{p\mid(\ell,p,\mathsf{add})\in\delta\}$ and
$\operatorname{Del}_{\delta}(\ell)=
\{p\mid(\ell,p,\mathsf{del})\in\delta\}$.
The repaired content is
$\operatorname{cont}^{\delta}(\ell)=
(\operatorname{cont}^{0}(\ell)\cup
\operatorname{Add}_{\delta}(\ell))\setminus
\operatorname{Del}_{\delta}(\ell)$.
Let $\delta_D=\delta\cap\repairs_D$ and
$\delta_G=\delta\cap\repairs_G$.
The action repairs $\delta_D$ produce a repaired shared domain
$\domain^{\delta_D}$. For each task $q$, the grounding repairs
replace its initial state and goal with
$\operatorname{cont}^{\delta_G}((q,\mathsf{init}))$ and
$\operatorname{cont}^{\delta_G}((q,\mathsf{goal}))$,
respectively, yielding $\task_q^{\delta_G}$.
The complete repaired system is
$\mathcal{I}^{\delta}=(\domain^{\delta_D},
\{\task_q^{\delta_G}\}_{q\in Q})$.

\paragraph{Minimum-Cost Joint Repair.}
\label{sec:joint-repair-problem}

A joint repair instance is
$R_J=(\mathcal{I}^{0},\mathcal{E},\repairs_J,c)$, where
$c:\repairs_J\rightarrow\mathbb{R}_{>0}$ assigns a positive
cost to every candidate repair.

A repair set $\delta\subseteq\repairs_J$ is
\emph{evidence-consistent} if, for every task $q$, the repaired
problem $(\domain^{\delta_D},\task_q^{\delta_G})$ is
evidence-consistent with $(\Pi_q^{+},\Pi_q^{-})$ according to Definition~\ref{def:evidence-consistency}.

% The joint repair problem selects
% $\delta_J^{*}\in\arg\min_{\delta\subseteq\repairs_J}
% \sum_{r\in\delta}c(r)$ subject to evidence consistency.

An optimal joint repair satisfies
\begin{equation}
\label{eq:joint-repair-objective}
    \delta_J^{*}\in{}
    \arg\min_{\delta\subseteq\repairs_J}
    \sum_{r\in\delta}c(r)\quad
    \text{s.t.}\ \ \delta \ \text{is evidence-consistent.}
\end{equation}
Action-only repair restricts $\delta$ to $\repairs_D$, while
grounding-only repair restricts it to $\repairs_G$. Under unit
costs, $c(r)=1$, the objective minimizes the number of atomic
edits.

The objective finds a minimum-cost explanation of the supplied
plan evidence, but it need not recover the unknown true
corruption. Different repair sets may produce the same failure
indices on all observed plans and are therefore indistinguishable
under $\mathcal{E}$. 
In particular, multiple evidence-consistent repair sets can attain the same minimum cost.
Evidence from multiple tasks can reduce
this ambiguity because it helps distinguish task-specific
grounding errors from action errors shared across tasks.

\paragraph{Computational complexity.}
Our objective searches for a minimum-cost repair over action
schemas, task-specific groundings, or their union. We therefore
characterize the computational difficulty of deciding whether an
evidence-consistent repair exists within a given edit budget.
Besides extending the known result for action repair, this
analysis shows that grounding repair is already intractable under
highly restricted conditions, motivating the conflict-guided
search developed in the next section.

We consider the \emph{explicit propositional setting}, in which
all facts and actions are fully instantiated and the candidate
repair universe is explicitly represented.
For $X\in\{D,G,J\}$, propositional $k$-bounded repair asks
whether there exists an evidence-consistent repair
$\delta\subseteq\repairs_X$ with $|\delta|\leq k$.

\begin{proposition}
\label{prop:repair-complexity}
Propositional $k$-bounded action-only, grounding-only, and joint
repair are NP-complete. Grounding-only repair remains NP-hard
for a single task with no positive plans, one-action negative
plans, and initial-state deletions as the only candidate repairs.
\end{proposition}

\begin{proof}
Membership in NP follows because a repair set is a
polynomial-size certificate whose evidence consistency can be
checked by applying its edits and replaying all supplied plans.
Action-only hardness follows from \citet{lin2025told}.
For grounding-only repair, reduce from \textsc{Hitting Set}.
For each element $e$, introduce an initially true atom $p_e$.
For each set $C_i$, introduce a one-action negative plan whose
action has positive preconditions
$\{p_e\mid e\in C_i\}$ and is required to fail initially.
The only candidate repairs delete atoms $p_e$ from the initial
state. Such a deletion makes the action for $C_i$ inapplicable
exactly when the selected elements intersect $C_i$. Hence, a
grounding repair of size at most $k$ exists exactly when the
original instance has a hitting set of size at most $k$.
Joint-repair NP-hardness follows by setting
$\repairs_D=\emptyset$.
\end{proof}

\section{Conflict-Guided Joint Repair}
\label{sec:method}

\paragraph{Why Joint Repair Is Necessary?}
Action repairs modify the shared domain and therefore affect all
tasks, whereas grounding repairs modify one task-specific initial
state or goal. This difference makes joint repair strictly more
expressive than action-only repair.

\begin{theorem}[Action-only repair is insufficient]
\label{thm:action-only-insufficient}
There exists a joint-repair instance containing both an action
corruption and a grounding corruption for which an
evidence-consistent joint repair exists, but no
evidence-consistent action-only repair exists.
\end{theorem}

\begin{proof}
% Consider one object $o$, predicates $p$ and $g$, and an action
% $\alpha(x)$ whose intended precondition and add effect are
% $\{p(x)\}$ and $\{g(x)\}$, respectively. Suppose the corrupted
% domain omits the precondition $p(x)$.
Consider one object $o$, predicates $p$ and $g$, and an action
schema $\alpha(x)$. In the corrupted domain,
$\operatorname{pre}_0^{+}(\alpha)=\varnothing$ and
$\operatorname{eff}_0^{+}(\alpha)=\{g(x)\}$.
The intended schema has the same add effect and requires
$p(x)$ as a precondition.
Let two tasks $q_1$ and $q_2$ have the same corrupted initial
state $\{p(o)\}$ and goal $\{g(o)\}$, although $p(o)$ is
spuriously present only in $q_1$. 
% For $\pi=\langle\alpha(o)\rangle$, require $\pi$ to fail at its first
% action in $q_1$ and solve $q_2$.
For $\pi=\langle\alpha(o)\rangle$, take
$(\pi,1)\in\Pi_{q_1}^{-}$ and $\pi\in\Pi_{q_2}^{+}$.
By Definition~\ref{def:evidence-consistency}, $\pi$ must fail
at its first action in $q_1$ and solve $q_2$.
A joint repair can add $p(x)$ to the precondition of $\alpha$
and delete $p(o)$ from the initial state of $q_1$. The repaired
plan then fails in $q_1$ and succeeds in $q_2$. By contrast, any
action-only repair leaves the two task descriptions identical.
Since they also share the repaired domain, $\pi$ must have the
same failure index in both tasks, contradicting the evidence.
\end{proof}

The separation arises because a shared action edit cannot
distinguish task-local grounding errors.

\paragraph{Unified Conflict-Guided Repair.}
Let $X\in\{D,G,J\}$ denote action-only, grounding-only, or joint
repair, with candidate universe $\repairs_X$, where
$\repairs_J=\repairs_D\cup\repairs_G$.
Rather than enumerate all subsets of $\repairs_X$, we iteratively
generate constraints from violated evidence.

\begin{definition}[Conditional conflict]
\label{def:conditional-conflict}
A pair $(C,A)$ with $C,A\subseteq\repairs_X$ is a sound
conditional conflict if every evidence-consistent repair
$\delta\subseteq\repairs_X$ satisfies
\begin{equation}
\label{eq:conditional-conflict}
    C\subseteq\delta
    \quad\Longrightarrow\quad
    A\cap\delta\neq\emptyset.
\end{equation}
It separates a candidate $\delta_X$ if
$C\subseteq\delta_X$ and $A\cap\delta_X=\emptyset$.
\end{definition}
Thus, a candidate must either remove some repair in $C$ or select
an alternative in $A$. When $C=\emptyset$, at least one repair
from $A$ is required. 

Let $\mathrm{MinCostHit}(\Phi,\repairs_X,c)$ return a minimum-cost repair satisfying every conflict in $\Phi$, or $\bot$ if none exists.
Algorithm~\ref{alg:conflict-repair} implements the unified
conflict-guided repair procedure. It alternates between computing
a minimum-cost candidate, validating it against all evidence,
and adding conflicts for the resulting violation witnesses.
$\mathrm{Violations}$ returns witnesses for positive plans
that become inapplicable or fail their goals, and for negative
plans that fail at the wrong position or incorrectly solve the
task. The same procedure is used for all three settings; only
$\repairs_X$ and the conflict generator differ.

\begin{algorithm}[t]
\caption{Unified Conflict-Guided Repair}
\label{alg:conflict-repair}
\begin{algorithmic}[1]
\STATE \textbf{Input:} setting $X$, universe $\repairs_X$,
evidence $\mathcal{E}$, and costs $c$
\STATE $\Phi\leftarrow\emptyset$
\WHILE{true}
    \STATE $\delta_X\leftarrow
    \mathrm{MinCostHit}(\Phi,\repairs_X,c)$
    \IF{$\delta_X=\bot$}
        \RETURN \textsc{NoSolution}
    \ENDIF
    \STATE $W\leftarrow
    \mathrm{Violations}(\delta_X,\mathcal{E})$
    \IF{$W=\emptyset$}
        \RETURN $\delta_X$
    \ENDIF
    \STATE $\Theta\leftarrow
    \displaystyle\bigcup_{w\in W}
    \mathrm{GenerateConflicts}_X(\delta_X,w)$
    \IF{$\Theta=\emptyset$}
        \RETURN \textsc{NoSolution}
    \ENDIF
    \STATE $\Phi\leftarrow\Phi\cup\Theta$
\ENDWHILE
\end{algorithmic}
\end{algorithm}

\paragraph{Conflict Generation.}
Conflict construction depends on whether every violated
condition must be corrected or whether correcting one condition
is sufficient.

For a positive plan, all actions and goal atoms must succeed.
Likewise, every action before the annotated failure point of a
negative plan must remain executable. Each violated
precondition or positive goal atom therefore induces a separate
conflict. By contrast, to block a negative plan at its annotated
action or terminal goal test, falsifying any one required
condition is sufficient, so the alternatives are combined into
one disjunctive conflict.

Action-level alternatives follow prior conflict-guided action
repair \cite{lin2023automated,lin2025told}. They may modify a
precondition of the witnessed action, an earlier effect that
supports a later precondition, or an effect that determines a
terminal goal atom.

Grounding alternatives modify the task-specific initial state or
goal. An initial-state edit is included only when its atom is
not overwritten before the witnessed state. Formally, an atom
$p$ is \emph{persistent} to position $i$ if no action
$a_1,\ldots,a_{i-1}$ adds or deletes $p$, and terminally
\emph{persistent} if this holds for the complete plan.

We abbreviate initial-state repairs as
$\mathsf{addInit}_q(p)$ and $\mathsf{delInit}_q(p)$, and goal
repairs as $\mathsf{addGoal}_q(p)$ and
$\mathsf{delGoal}_q(p)$.
Grounding conflicts are generated according to the observed
violation. If an action that must be executable fails, each
violated positive precondition may be repaired by
$\mathsf{addInit}_q(p)$, and each violated negative precondition
by $\mathsf{delInit}_q(p)$, provided that $p$ persists to the
witnessed action. The same construction is used when a negative
plan fails before its annotated failure position. If a positive
plan reaches the terminal state but fails its goal, then for each
false goal atom $p\in g_q$, the alternatives are
$\mathsf{delGoal}_q(p)$ or, when $p$ is terminally persistent,
$\mathsf{addInit}_q(p)$.

If an annotated negative action $a_\kappa$ remains applicable,
it is sufficient to falsify any one of its preconditions.
Accordingly, the alternatives include
$\mathsf{delInit}_q(p)$ for a persistent positive precondition
and $\mathsf{addInit}_q(p)$ for a persistent negative
precondition. If a negative plan incorrectly satisfies its
terminal goal, the alternatives may falsify a persistently
supported goal atom or add an admissible goal atom that is false
in the negative terminal state but true in every validated
positive terminal state for the same task.

The conditioning set $C_G$ contains currently selected grounding
repairs on which the witness analysis depends. The resulting
conflict can therefore be resolved either by withdrawing one of
these repairs or by selecting an alternative from $A_G$.

\paragraph{Joint Conflict Construction.}
For a witness $w$, let $(C_D,A_D)$ and $(C_G,A_G)$ be the
action- and grounding-level conflicts derived from the same
repaired trace. Joint repair combines their explanations:
\begin{equation}
\label{eq:joint-conflict}
    C_J=C_D\cup C_G,
    \qquad
    A_J=A_D\cup A_G.
\end{equation}
Thus, the search may resolve one violation through either a
shared action edit or a task-specific grounding edit. For
example, a missing atom before an action may be restored by
editing an earlier effect, removing an erroneous precondition,
or changing the initial state when the atom is persistent.
Action-only and grounding-only repair instead use their
respective generators directly.

\paragraph{Correctness and Optimality.}
Nonterminal action conflicts inherit their validity from prior
work \cite{lin2023automated,lin2025told}. The same argument
extends to terminal action conflicts and grounding conflicts.

\begin{lemma}[Conflict validity]
\label{lem:conflict-validity}
Suppose the alternatives generated for a witness exhaust all
admissible repairs capable of resolving it while the conditioning
repairs are retained. Then the resulting action, grounding, or
joint conflict is sound and separates the current candidate.
\end{lemma}

\begin{proof}
By exhaustiveness, any evidence-consistent repair retaining $C$
must select some repair in $A$, establishing
Eq.~\eqref{eq:conditional-conflict}. By construction, the
current candidate contains $C$ and contains no repair in $A$;
hence, the conflict separates it. Eq.~\eqref{eq:joint-conflict}
preserves both properties because it combines alternatives for
the same witness and repaired trace.
\end{proof}

\begin{theorem}[Guarantees of conflict-guided repair]
\label{thm:conflict-repair-guarantees}
Assume that $\repairs_X$ is finite,
$\mathrm{MinCostHit}$ is exact, evidence validation is exact,
and every invalid candidate yields a sound separating conflict
whenever an evidence-consistent repair exists. Then
Algorithm~\ref{alg:conflict-repair} terminates. It returns
\textsc{NoSolution} exactly when no evidence-consistent repair
exists in $\repairs_X$; otherwise, it returns a minimum-cost
evidence-consistent repair.
\end{theorem}

\begin{proof}
Each invalid candidate is excluded by a separating conflict and
cannot recur. Since $\repairs_X$ is finite, the algorithm
terminates. Sound conflicts are satisfied by every
evidence-consistent repair, so they never eliminate a valid
solution. A returned repair has passed all evidence checks,
whereas an empty conflict set for an invalid candidate implies
no solution exists by exhaustiveness. Finally,
$\mathrm{MinCostHit}$ always returns a least-cost candidate
satisfying all learned conflicts, which are also satisfied by
every evidence-consistent repair. The first validated candidate
is therefore globally minimum-cost.
\end{proof}

\section{Experimental Evaluation}
\label{sec:experiments}

\begin{table*}[t]
\centering
{
\small
\setlength{\tabcolsep}{1mm}
\begin{tabular*}{\textwidth}{
@{\extracolsep{\fill}}lrrlrrrrrr@{}}
\toprule
Error Type Setting
& Tasks
& Errors
& Method
& Repaired
& Edits
& Correct
& Precision
& Recall
\\
\midrule
Action-only$^\dagger$
& 405 & 76
& \textsc{ActionRepair}$^\dagger$
& 15/15 & 41 & 26 & 63.41\% & 34.21\% \\
& 405 & 76
& \textsc{GroundingRepair} (Ours)
& 1/15 & 150 & 0 & 0.00\% & 0.00\% \\
& 405 & 76
& \textsc{JointRepair} (Ours)
& 15/15 & 41 & 26 & 63.41\% & 34.21\% \\
\midrule
Grounding-only
& 237 & 313
& \textsc{ActionRepair}$^\dagger$
& 0/24 & 0 & 0 & -- & 0.00\% \\
& 237 & 313
& \textsc{GroundingRepair} (Ours)
& 24/24 & 303 & 198 & 65.35\% & 63.26\% \\
& 237 & 313
& \textsc{JointRepair} (Ours)
& 24/24 & 265 & 99 & 37.36\% & 31.63\% \\
\midrule
Mixed
& 200 & 240
& \textsc{ActionRepair}$^\dagger$
& 1/20 & 10 & 2 & 20.00\% & 0.83\% \\
& 200 & 240
& \textsc{GroundingRepair} (Ours)
& 0/20 & 0 & 0 & -- & 0.00\% \\
& 200 & 240
& \textsc{JointRepair} (Ours)
& 20/20 & 208 & 94 & 45.19\% & 39.17\% \\
\bottomrule
\end{tabular*}
}
\caption{Aggregate results across the three corruption settings.
$^\dagger$ denotes the action-only benchmark and
\textsc{ActionRepair}, both adopted from prior work
\cite{lin2025told}. Errors is the number of injected
corruptions, and Repaired reports evidence-consistent domain
groups. Edits and Correct are micro-aggregated totals.}
\label{tab:overall}
\end{table*}

\begin{table}[t]
\centering
\begin{tabular*}{\columnwidth}{@{\extracolsep{\fill}}ccccc@{}}
\toprule
$A \backslash G$ & 2 & 5 & 10 & 15 \\
\midrule
1 & 2/1/\textbf{5} & 0/1/\textbf{5}
  & 0/1/\textbf{5} & 0/1/\textbf{5} \\
2 & 2/0/\textbf{5} & 0/0/\textbf{5}
  & 0/0/\textbf{5} & 0/0/\textbf{5} \\
4 & 3/0/\textbf{5} & 0/0/\textbf{5}
  & 0/0/\textbf{5} & 0/0/\textbf{5} \\
6 & 3/0/\textbf{5} & 0/0/\textbf{5}
  & 0/0/\textbf{5} & 0/0/\textbf{5} \\
\bottomrule
\end{tabular*}
\caption{Sensitivity to action ($A$) and grounding ($G$)
corruption levels. Entries report successful repairs
out of five for \textsc{ActionRepair}/\textsc{GroundingRepair}/\textsc{JointRepair}.}
\label{tab:corruption}
\end{table}

% We adopt the action-repair method of \cite{lin2025told} as the
% action-only baseline. It provides the closest existing
% counterpart to our setting: both methods use positive and
% annotated negative plan evidence, allow additions and deletions
% to lifted action preconditions and effects, and optimize for a
% minimum-cardinality repair. Moreover, the method has been
% evaluated extensively on randomly corrupted domains from the
% Fast Downward benchmark suite \cite{helmert2006fast}.

Our evaluation examines three questions: 1) whether action repair
remains sufficient when grounding errors are present, 2) whether
access to both repair types is necessary when action and
grounding errors coexist, and 3) how their relative costs affect
error attribution and computational robustness.

We evaluate repair quality from two perspectives.
\emph{Repaired} indicates whether the returned model is
consistent with all observed plan evidence, while \emph{precision}
and \emph{recall} measure whether the returned edits exactly recover
the injected errors.

\subsection{Experimental Configuration}
\label{sec:experimental-setup}

All experiments are conducted
on an AMD Ryzen 7 5800H processor with 32~GB of memory. To reflect
practical embodied planning systems, in which flaws may arise
from action knowledge, task grounding, or both, we evaluate
action-only, grounding-only, and mixed corruption settings.

\paragraph{Benchmarks.}
We evaluate three corruption settings. The action-only benchmark
is adopted from \citet{lin2025told}. We construct the
grounding-only and mixed benchmarks from classical planning
domains in the Fast Downward collection \cite{helmert2006fast}.
The grounding-only benchmark keeps the
action domain fixed and corrupts task-specific initial states or
goals. The mixed benchmark additionally corrupts shared action preconditions or effects.

The action-only benchmark contains 15 domain groups, 405 tasks,
76 action corruptions, 253 positive plans, and 135 annotated
negative plans. The grounding-only benchmark contains 24 groups,
237 tasks, 313 grounding corruptions, 237 positive plans, and
108 negative plans. The mixed benchmark contains 20 groups,
200 tasks, 240 corruptions, 200 positive plans, and 55 negative
plans. Each mixed group contains 10 tasks, two shared action
corruptions, and one task-specific grounding corruption per task.

\paragraph{Corruption and evidence construction.}
For each trusted problem
$(\domain^\star,\task_q^\star)$, we use Fast Downward with a 15-minute timeout to generate a reference plan $\pi_q^\star$, retaining only independently verified solutions.
We sample corruptions from atoms appearing along the execution
trace of $\pi_q^\star$, focusing on errors that can affect
observed behavior. Action corruptions modify lifted
preconditions or effects following \cite{lin2025told}, while
grounding corruptions add or delete well-typed initial-state or
goal atoms.

After each corruption, we replay $\pi_q^\star$ in the corrupted
problem. If it no longer solves the task, it is recorded as
positive evidence. Otherwise, we search for at most 300 seconds
for a plan that solves the corrupted problem but fails in the
trusted problem and record its failure position as annotated
negative evidence. All retained evidence is revalidated after
each new corruption. We retain a corruption only if removing it
changes at least one recorded plan outcome, ensuring that every
injected error is observable.
% , though not necessarily uniquely identifiable.
Trusted models and injection records are used only to construct
the benchmarks and evaluate exact recovery. Repair methods
receive only the corrupted system and its plan evidence.

\paragraph{Methods and metrics.}
The method of \cite{lin2025told}, which uses the same plan
evidence and lifted action edits, serves as
\textsc{ActionRepair}, our action-only baseline.
\textsc{GroundingRepair} modifies only task-specific initial
states and goals, while \textsc{JointRepair} searches the union
of both repair spaces. All atomic edits have unit cost in the
main comparison, so each method returns a minimum-cardinality
evidence-consistent repair within its repair space.

Each method--group configuration is evaluated in five runs with
a 300-second timeout. A group is counted as \emph{repaired} only
if every run returns an evidence-consistent model. We also report
micro-aggregated exact-match precision and recall:
$\mathrm{Precision}=N_{\mathrm{cor}}/N_{\mathrm{ret}}$ and
$\mathrm{Recall}=N_{\mathrm{cor}}/N_{\mathrm{inj}}$,
where $N_{\mathrm{ret}}$, $N_{\mathrm{inj}}$, and
$N_{\mathrm{cor}}$ are the numbers of returned edits, injected
corruptions, and exact matches, respectively. A match requires
the repair location, predicate, arguments, and edit direction to
agree.

\begin{table*}[t]
\centering
{
\small
\setlength{\tabcolsep}{1mm}
\begin{tabular*}{\textwidth}{
@{\extracolsep{\fill}}llcccc@{}}
\toprule
Cost scheme
& Parameter
& Solved
& Overall P/R (\%)
& Action P/R (\%)
& Grounding P/R (\%) \\
\midrule
Fixed
& $\lambda=0.25$
& $85\%$
& $16.32/12.92$
& $14.29/47.50$
& $21.05/6.00$ \\
Fixed
& $\lambda=0.5$
& $90\%$
& $25.13/19.58$
& $17.54/50.00$
& $36.99/13.50$ \\
Fixed
& $\lambda=1$
& $100\%$
& $45.19/39.17$
& $25.00/52.50$
& $58.87/36.50$ \\
Fixed
& $\lambda=2$
& $100\%$
& $56.87/50.00$
& $44.44/50.00$
& $60.24/50.00$ \\
Fixed
& $\lambda=5$
& $100\%$
& $67.10/64.58$
& $57.58/47.50$
& $68.69/\mathbf{68.00}$ \\
Fixed
& $\lambda=10$
& $100\%$
& $67.97/\mathbf{65.42}$
& $63.64/52.50$
& $68.69/\mathbf{68.00}$ \\
Fixed
& $\lambda=15$
& $95\%$
& $64.63/61.67$
& $63.33/47.50$
& $64.82/64.50$ \\
Fixed
& $\lambda=20$
& $95\%$
& $64.63/61.67$
& $63.33/47.50$
& $64.82/64.50$ \\
\midrule
Scope-aware
& $\mu=0.25$
& $90\%$
& $63.02/50.42$
& $62.16/\mathbf{57.50}$
& $63.23/49.00$ \\
Scope-aware
& $\mu=0.5$
& $95\%$
& $69.44/62.50$
& $68.75/55.00$
& $69.57/64.00$ \\
Scope-aware
& $\mu=1$
& $95\%$
& $\mathbf{69.86}/63.75$
& $\mathbf{70.97}/55.00$
& $\mathbf{69.68}/65.50$ \\
Scope-aware
& $\mu=2$
& $95\%$
& $69.55/63.75$
& $\mathbf{70.97}/55.00$
& $69.31/65.50$ \\
Scope-aware
& $\mu=5$
& $95\%$
& $64.78/62.08$
& $70.00/52.50$
& $64.00/64.00$ \\
\bottomrule
\end{tabular*}
}
\caption{Sensitivity to repair costs on the mixed-corruption
benchmark. Solved is the percentage of domain groups completed
within 300 seconds; all remaining groups timed out. Bold
indicates the best value in each precision or recall column.}
\label{tab:cost-ablation}
\end{table*}

\subsection{Repair-Space Comparison}
\label{sec:repair-space-comparison}

\paragraph{Single-source corruptions.}
Table~\ref{tab:overall} shows that repair success depends
strongly on whether the required edit type is available. On the
action-only benchmark, \textsc{ActionRepair} and
\textsc{JointRepair} repair all 15 groups, whereas
\textsc{GroundingRepair} repairs only one and recovers no
injected error. Thus, a mismatched repair space may occasionally
explain the evidence without correcting its source.

The pattern reverses under grounding-only corruptions.
\textsc{GroundingRepair} and \textsc{JointRepair} repair all
24 groups, while \textsc{ActionRepair} repairs none. However,
the joint method obtains lower precision and recall than
grounding-only repair. Under unit costs, one shared action edit
may replace several task-specific grounding edits, producing a
compact evidence-consistent explanation that differs from the
injected cause. The larger repair space therefore improves
expressivity but increases attribution ambiguity.

\paragraph{Mixed corruptions.}
Under mixed corruptions, \textsc{ActionRepair} repairs only
1 of 20 groups and \textsc{GroundingRepair} repairs none, whereas
\textsc{JointRepair} repairs all 20. Hence, 19 groups can be
repaired only when both edit types are available. The restricted
methods fail for complementary reasons: action repair cannot
directly correct task-specific facts, while grounding repair
cannot correct shared action knowledge. Their combination is therefore not merely more flexible; it is necessary when both error types coexist.

\textsc{JointRepair} returns 208 edits, including $94$ exact
corrections, giving $45.19\%$ precision and $39.17\%$ recall.
Although fewer than the $240$ injected corruptions, these edits satisfy all evidence. This again reflects that one shared edit may explain multiple witnesses and that finite evidence need not uniquely recover the injected corruption process. The mean runtime is 1.734 seconds per mixed domain group.

% \paragraph{Sensitivity to evidence size and corruption levels.}
% Varying the number of tasks per domain from 2 to 10,
% JointRepair maintains 100\% completion, with precision
% and recall generally improving as more evidence becomes
% available. 
% Table~\ref{tab:corruption} shows that
% ActionRepair succeeds only at the lowest grounding
% corruption level, while GroundingRepair succeeds only
% at the lowest action corruption level. JointRepair
% achieves full completion across all 16 configurations
% (80/80), demonstrating robustness to varying
% corruption levels.

\paragraph{Sensitivity to corruption levels.}
To test whether the completion advantage of \textsc{JointRepair} holds
across mixed-corruption settings, we vary the action
and grounding corruption levels independently.
Table~\ref{tab:corruption} shows that \textsc{ActionRepair} achieves partial
success only at the lowest grounding corruption level, and
\textsc{GroundingRepair} achieves partial success only at the lowest
action corruption level. 
\textsc{JointRepair} maintains full completion across all 16 configurations (80/80), demonstrating robustness to varying corruption levels.

\subsection{Sensitivity to Repair Costs}
\label{sec:cost-ablation}

Unit costs are neutral with respect to repair type but not repair
scope: a grounding edit affects one task, whereas a lifted action
edit may affect many grounded actions and explain evidence across
multiple tasks. We therefore evaluate two alternative cost
schemes on the mixed benchmark.
The fixed-cost scheme assigns $c_G(r)=1$ and
$c_D(r)=\lambda$, where
$\lambda\in\{0.25,0.5,1,2,5,10,15,20\}$.
The scope-aware scheme assigns $c_G(r)=1$ and
$c_D(r)=1+\mu\log\!\left(1+N_{\mathrm{affected}}(r)\right)$,
where $N_{\mathrm{affected}}(r)$ is the number of grounded action
instances affected by repair $r$, and
$\mu\in\{0.25,0.5,1,2,5\}$. All configurations use the same
joint repair universe; differences in solved rate therefore
result from search behavior under the timeout rather than
representational expressivity.

\paragraph{Results.}
Table~\ref{tab:cost-ablation} shows that cheap action edits lead
to poor attribution. At $\lambda=0.25$, overall precision and
recall fall to $16.32\%$ and $12.92\%$, and grounding recall
falls to $6.00\%$. Increasing $\lambda$ improves recovery up to a
moderate penalty: from $\lambda=1$ to $\lambda=10$, overall
precision and recall increase from $45.19\%/39.17\%$ to
$67.97\%/65.42\%$, while grounding recall increases from
$36.50\%$ to $68.00\%$. All groups are solved for
$\lambda\in\{1,2,5,10\}$, whereas larger penalties reduce both
recovery and completion.
The results reveal that
unit costs are type-neutral but not scope-neutral.

Scope-aware costs provide a broad stable region. For
$\mu\in\{0.5,1,2\}$, overall precision remains around
$69\%$--$70\%$ and recall around $63\%$--$64\%$, with balanced action and grounding precision near $70\%$. 
Penalizing action edits according to their grounded influence
hence improves attribution without assigning the same
penalty to every schema edit.
However, scope-aware costs solve at most $95\%$ of groups and therefore do not uniformly dominate fixed costs.

\paragraph{Overall takeaway.}
The repair space determines which inconsistencies can
be resolved, while repair costs influence error attribution.
Joint repair consistently outperforms restricted methods
under mixed corruptions. Moderate penalties on shared
action edits improve exact recovery, whereas excessive
penalties can reduce recovery and completion.

\section{Conclusion}

We introduced Joint Grounding--Action Repair for
embodied planning systems with potentially flawed
action schemas and task-specific grounding. We
characterized its computational complexity and
developed a conflict-guided algorithm for finding
minimum-cost repairs consistent with plan evidence.
Our theoretical analysis establishes that action-only
repair can be insufficient, while experiments demonstrate
the complementary roles of both repair spaces under
mixed corruptions. The cost analysis further reveals
that finite evidence may admit multiple explanations,
making error attribution sensitive to repair costs.

Our guarantees concern the supplied evidence and do
not establish generalization to unseen plans or tasks.
Future work includes collecting richer cross-task
evidence, learning reliability-aware repair costs,
relaxing precise failure annotations, incorporating
perceptual uncertainty, and validating joint repair
in end-to-end robotic systems.

\section*{Acknowledgments}
This work was supported by the National Natural Science Foundation of China (Grant No. 62576229).

We thank all anonymous reviewers for their insightful
comments and constructive suggestions, which helped
improve the clarity and quality of this paper.

\bibliography{references}

\end{document}